# Stain and shift monitoring in digital pathology AI: can a monitor tell when changes harm diagnostic accuracy? A pre-registered five-hospital study

**Abhishek Thakur, MBBS, MS, PhD Candidate**

ORCID: 0000-0003-3978-1302

Data Sciences, Harrisburg University of Science and Technology, Harrisburg, Pennsylvania, USA

Correspondence: a.thakur949@outlook.com

## Abstract

**Background.** After a laboratory changes its stain, scanner or workflow, a pathology artificial intelligence (AI) model keeps returning confident answers whether or not its accuracy has fallen. A monitor that reads no diagnoses (a label-free monitor) could say when a labelled check is due, but only if its alarms follow lost accuracy rather than any change in the images.

**Methods.** In a pre-registered study on CAMELYON17 (five hospitals; 11,763 image tiles), each hospital was held out in turn, and a ResNet-50 tumour classifier was trained under four stain-handling conditions, three times each (60 models). Harm was the loss of the area under the ROC curve (AUROC), measured with diagnoses the monitors never saw. Five kinds of image damage were applied at 36 strengths matched on colour difference (CIELAB $\Delta E$). Monitors read pixel statistics, features from a public image model, or the deployed model's own features and outputs.

**Results.** Monitor signals rose with harm in almost every fold and condition. They ranked it no better than two measures of image change computed against the original tile, and at equal colour difference they ordered kinds of damage by harm little better than chance. A null check that split training slides held the 5% false-alarm budget for two monitors and exceeded it for the third. Split by the dataset's artificial patients (groups of five slides from different people at one hospital), the pixel and image-feature monitors alarmed in 29 to 55% of no-change comparisons. Permuting whole artificial patients and fitting the feature compression on both batches together brought this close to the budget (1.0 to 6.0% by fold). In an exploratory analysis, accuracy at a 0.5 threshold fell by 21 points at one held-out hospital while AUROC changed by 0.008. The fall came from tiles outlined as tumour on two slides, whose content awaits pathologist review.

**Conclusions.** A monitor's false alarms should be tested on data split the way deployment splits it, and its alarms graded at the decision threshold. Both rules are carried into a confirmatory study on The Cancer Genome Atlas (TCGA), registered before analysis.

## 1. Introduction

A deployed pathology model gives no sign when the slides reaching it change. The site that prepared a slide leaves a signature that deep models can read: in TCGA, the submitting site could be predicted with an AUROC (area under the receiver operating characteristic curve; 0.5 is chance, 1.0 perfect) of 0.964 to 0.998, and with an average above 0.85 after stain normalisation [1]. Whether a given change costs a model accuracy is a separate question, and the one a laboratory needs answered. This study is set in the sentinel lymph node in breast cancer (the first node to drain the tumour, removed at surgery and examined for spread). There, "the presence of lymph node metastases is one of the most important factors in breast cancer prognosis", and the stage assigned from the nodes guides whether further lymph node dissection or axillary radiotherapy is performed [2]. A model whose sensitivity falls after a change in staining or scanning can miss metastases. AUROC summarises how well a model ranks cases, and it can stay flat while sensitivity at the model's threshold falls (Section 5.5).

US rules do not yet say how a laboratory should check a deployed model. Under the Clinical Laboratory Improvement Amendments (CLIA), a laboratory must verify, at least twice a year, the accuracy of any test that external proficiency testing does not cover. For proficiency testing, pathology means gynaecologic cytology only, so histopathology falls under that duty [3,4]. The methods listed in federal survey guidance each rely on a known answer or a comparator, and the guidance does not mention algorithms [5]. Whether the duty reaches a deployed AI model is contested. The College of American Pathologists has said that AI models "may undergo performance drift and must be monitored" [6]. In July 2026 the Centers for Medicare & Medicaid Services (CMS) and the Centers for Disease Control and Prevention asked laboratories what methods they use to verify AI tools [7]. CMS's payment rule for 2027 treats stand-alone algorithmic analyses, including pathology image algorithms, as tests that may not need a CLIA laboratory, while stating that it changes no CLIA requirement [8]. The regulation for pathology AI software tells users to apply "appropriate procedures and safeguards" and names no method [9]. None of the seven devices that the US Food and Drug Administration (FDA) lists under the pathology AI product codes has post-deployment monitoring language in its public decision summary. Appendix A gives the exact wording.

Labels are the obstacle. Checking a model against the truth takes pathologist time, or a reference test that may not be available where the model is used [10]. A monitor that reads no labels could say when a labelled check is worth its cost, between scheduled verifications, as drift detection has been proposed to do in radiology [11]. That works only if the monitor's alarm tracks harm.

The first difficulty is that image change is not harm. MMC+, a drift monitor for chest radiographs, reports that drift "does not invariably correlate directly to performance degradation" [12], and standard measures of how different two image sets are (Fréchet distance, maximum mean discrepancy) did not reliably estimate a classifier's accuracy after a change [13]. Detectors of harmful change are usually evaluated on changes already known to be harmful; Detectron's Camelyon17 evaluation used one held-out hospital, with the image tile as the unit [14]. On Camelyon17 patches, input-shift tests flagged two hospitals alike although only one degraded a pathology vision-language model [15]. I know of no evaluation that grades monitors against harm across several kinds of damage matched in size.

The second is that radiology monitors draw part of their signal from the image header (Digital Imaging and Communications in Medicine, DICOM) [16]. A DICOM standard for whole-slide images exists [17], but in practice preparation details such as stain lot, section thickness and fixation are not usually stored with the image in machine-readable form, so a pathology monitor must work from the pixels.

The third is that alarm calibration is rarely tested on real clinical data divided as deployment divides it. A false-alarm rate checked on random samples from the source can look sound and still fail when new patients or sites arrive (Section 5.4). All three rest on a formal limit: estimating a model's accuracy without labels is, in general, as hard as building the best possible model, so any label-free method relies on assumptions about the kind of change [18]. A monitor's claim therefore has to be graded once, on labelled data, across kinds of change.

This paper reports a pre-registered evaluation study on a public five-hospital dataset. It proposes no new monitor. It asks whether standard monitors track harm, here a measured loss of accuracy (the drop in AUROC; Section 4.5), and how such monitors should be tested. It makes four contributions:

1. **A harm-referenced test for label-free monitors.** Monitors are graded against measured accuracy loss across five kinds of image damage at doses matched on colour difference. Two paired measures of image change, which a deployed monitor could not compute, serve as baselines, so that tracking harm can be separated from tracking the size of a change.
2. **An access ladder.** The question is asked at three levels of access to the deployed model, from pixels alone to the model's own features and outputs.
3. **A measured false-alarm failure on clustered data.** A null check split by slide held the false-alarm budget for two monitors and exceeded it for the third; split by artificial patient, the two image-based monitors alarmed in 29 to 55% of comparisons (94 to 99% for a ResNet-50 variant), while the third stayed at or below 1%. Two corrections, both standard requirements of permutation testing whose effect is measured here on clinical data, bring the rate close to the budget (means 0.023 to 0.042 over folds; single folds up to 0.060).
4. **A public, pre-registered record.** The plan was committed before any test tile was scored, deviations are dated, post-hoc analyses are labelled, and each hypothesis is reported whichever way it fell.

## 2. Related work

**Detecting shift.** Rabanser and colleagues compared methods for detecting dataset shift and found that two-sample tests on representations from pre-trained classifiers worked best; they treated judging whether a shift is harmful as a further step [19]. Shift can also be detected from a model's outputs alone, treating the model as a black box [20]. In radiology, CheXstray combined the image files' technical metadata, a compressed summary of each image and the model's outputs into one agreement score on chest X-rays [16]. MMC+ extended this with a large pre-trained image model on 90,581 studies across the COVID-19 period at one hospital [12]. Both use labels on a reference window at the start, and none afterwards. Kore and colleagues found that monitoring performance alone is a poor proxy for detecting data drift, that detection depends heavily on sample size, and that a drift alarm can trigger the more expensive labelled evaluation [11].

**Harmful shift and performance without labels.** Detectron trains classifiers to agree with a deployed model on source data and to disagree on test data. On WILDS Camelyon17 it detected the shift to a held-out hospital in 97% of tests with ten patches [14]. Amoukou and colleagues track a learned stand-in for the error rate over time, with false-alarm control, using a labelled calibration set [21]. WATCH weights conformal test martingales so that they adapt to mild shifts in the inputs while detecting harmful ones quickly; its data points are feature-label pairs, so its test for harm needs each case's label as it arrives [22]. Estimates built on the model's own confidence have done better than distances between image sets: the difference between average confidence on source and target data tracked the change in accuracy over a variety of shifts [13], and a confidence threshold learned on labelled source data predicts target accuracy from unlabelled data [18]. Both read only the model's outputs. Label-free estimates of clinical metrics have been benchmarked on chest radiographs, where a change in how common the disease was exposed failures [23]. Re-aligning a model's outputs without labels has restored sensitivity and specificity after scanner changes in mammography and on Camelyon17 image tiles [24]. SUDO evaluates a model on unlabelled data in the wild, including histopathology patches, to flag unreliable predictions and inform the choice of model [25], and a score built on it has ranked candidate models for an unlabelled target hospital [26]. Choosing among models does not show whether one deployed model has just been harmed.

**Two-sample tests and out-of-distribution scores.** The monitors here use a kernel two-sample statistic, maximum mean discrepancy (MMD) [27], and two out-of-distribution scores, the Mahalanobis distance [28] and the energy score [29]. Each has stronger relatives. Aggregating MMD over many kernels raises its power against a wide range of changes [30,31]. In medical imaging, the network layer at which a Mahalanobis distance works best depends on the kind of artefact, and combining detectors at several depths is more robust [32]. A recent, stronger detector scores the residuals of a small autoencoder on foundation-model embeddings with a Mahalanobis distance [33]. These methods are built to detect change. A more sensitive detector of change can be a worse detector of harm if it also reacts more strongly to harmless change, and the matched-dose arm is designed to expose that.

**Sequential monitoring.** Conformal test martingales detect a change in a stream of cases with a guaranteed bound on false alarms and need no model of the change [34]. Recent work shows that standard versions can detect late, constructs conformal e-processes with optimal delay, and separates two error criteria: the probability of any false alarm, and the average run length between false alarms [35]. The confirmatory study's stream monitors (Section 4.10) belong to this family.

**Robustness and quality control in pathology.** The closest protocol measures how far finished models' AUROC changes under simulated staining, before deployment and with a labelled test set. Across 306 models, robustness and reference performance were weakly related ($r = -0.28$; $-0.51$ within one extractor), and median stain-only effects were at most about 0.6 percentage points of AUROC [36]. Graded synthetic artefacts reduced a prostate cancer model's accuracy as their severity rose, a stress test close to the damage arm here [37], and stain augmentation and normalisation change how convolutional networks generalise across centres [38]. A distance measured in a model's own internal features has been proposed to flag data the model will handle poorly [39]. Out-of-distribution detection for whole-slide images [40] and automated quality control at enterprise scale [41] ask whether a slide is in scope or acceptable. The quality-control study also reports 20 weeks without drift in its own deployed model, judged from stable daily detection rates and technician audits [41]. Neither tests whether a label-free monitor can tell when a diagnostic model has been harmed. Aggregate metrics can also hide failures confined to a subgroup of cases [42], as happened in Section 5.5.

## 3. Objectives and scope

1. Test whether label-free monitors track harm, at three levels of access to the deployed model.
2. Fix the analysis in advance, including the unit of inference and the false-alarm check.
3. Report what the study found, and what it changed in the procedure carried into a confirmatory study.

The scope is detection: has this batch moved far enough that the model may be wrong? Describing where the drift lies, and prescribing a fix, are later stages (Section 6).

**Terms used in this paper.**

- *Harm*: a measured loss of the deployed model's accuracy, here the drop in AUROC ($\Delta G$, Section 4.5).
- *Label-free monitor*: a test that compares a new batch of images with a reference batch without reading any diagnosis. In this study, labels are used to train the classifier, to balance the batches (one tumour tile to one normal) and to grade the monitor; the monitor itself never reads them.

- *Reference batch* and *deployment batch*: the images the monitor treats as normal, and the new images it checks.
- *Tier*: the level of access a monitor needs to the deployed model (Table 2).
- *Family* and *dose*: a kind of synthetic image damage, and its strength, measured as colour difference ($\Delta E$).
- *False-alarm budget*: the share of no-change comparisons in which a monitor may alarm, here at most 5% ($\alpha = 0.05$). A *null check* measures that share on data where nothing has changed.
- *Artificial patient*: CAMELYON17's grouping of five slides from different people of one hospital (Section 4.2).

# 4. Methods

## 4.1 Pre-registration and timeline

The analysis plan was committed as `docs/analysis_plan.md` (commit `927e44b`) on 2 November 2026 at 11:50 EST, before any test-set result was computed. The study's public repository was created on 5 November 2026, three days after this commit, and carries it unchanged [43]: anyone can check there that the commit holds the plan and that the plan has not been edited since. A commit's date, however, is written by the author's own computer, so the public repository cannot by itself show when the plan was written. The independent record is GitHub's server log of the push to the study's private working repository, which dates it to 16:50:23 UTC on 2 November 2026, the minute of the commit; it can be shown to editors on request. The training code refuses to score test data unless that file is committed unchanged, and each run records the commit it ran under. The plan has not been edited since. Later changes are numbered, dated deviations (Table 4). Post-hoc analyses were written down and committed before they ran, except the exploratory analysis in Section 5.5. This study was not entered in a third-party registry (the confirmatory study was, Section 4.10). The study recruits no patients and is not a clinical trial. This manuscript was written after the study.

## 4.2 Data

CAMELYON17 contains sentinel lymph node slides stained with haematoxylin and eosin (H&E), from five Dutch hospitals. The procedures date from between 2006 and 2016, with the years varying by centre [2,44]. Slides from three hospitals were scanned at one of them on a 3DHistech Pannoramic Flash II 250; the other two used a Hamamatsu NanoZoomer-XR and a Philips Ultrafast [2,44]. Hospitals are referred to by dataset number, 0 to 4. Hospitals 0, 1 and 3 share the 3DHistech scanner (as the slide headers' pixel sizes also show), so differences among them reflect the laboratory and not the scanner. Slides are cut into square tiles 128 µm across, imaged at 0.5 µm per pixel, that do not overlap (at most 0.10% of a tile). The tile set is frozen: its SHA-256 digest is recorded, and every run checks it before reading a tile (Table 1).

### Table 1. Sample sizes.

| Item | Count |
| --- | --- |
| Tiles | 11,763 (5,890 tumour, 5,873 normal) |
| Hospitals, scanner types | 5, 3 |
| Artificial patients with usable tiles | 98 |
| Artificial patients with tumour tiles | 4 to 7 per hospital, 29 in all; outlines exist on 34 slides, of which 32 yield tumour tiles |
| Artificial patients with tumour, per fold | in-hospital test set 12 to 15; held-out hospital 4 to 7 |
| Tile dependence | 3,698 tumour-tumour tile pairs touch edge to edge |
| Training runs | 4 conditions × 5 folds × 3 repeat runs = 60 |
| Synthetic conditions | 5 kinds of damage, 36 strengths |

> **CAMELYON17's patients are not people.** To balance stage across centres, the organisers created "artificial patients", "grouping 5 WSIs from different patients from a single center as being from one individual" [44], where WSI means whole-slide image. Throughout this paper, "patient" in a CAMELYON17 result means that grouping.

Three consequences follow.

- The real unit of tumour data is the outlined slide: 26 of the 29 artificial patients with tumour tiles contribute a single slide.
- Real patient identifiers are not public, so a split by artificial patient cannot guarantee that real patients are separated. The five centres contributed slides from 130, 144, 129, 168 and 140 lymph node resections [44], 711 in all, against 1,000 slides. Many real patients therefore contribute more than one slide, necessarily to different artificial patients, and these can fall on both sides of a split within a hospital. A held-out hospital shares no real patients with the training set. Performance within the training hospitals may therefore be optimistic, the gap at the held-out hospital overstated, and false-alarm rates on truly new people higher than measured here; public data cannot say by how much. The synthetic arm compares the same tiles with and without damage, so it is less exposed.
- An artificial patient's slides share a hospital and not a person. Section 5.4 shows that the shared hospital, not biology, makes them behave as a block.

The binding limit is the number of outlined slides. Results from the five real hospitals are therefore descriptive, and formal tests use the synthetic arm.

### 4.3 Folds

Each hospital is held out in turn as the new hospital (leave-one-hospital-out). Each round, or fold, is an external validation, and rotating them shows how much the result varies by site; epidemiologists call this internal-external cross-validation [45]. Within each hospital, artificial patients are split 70/15/15, with none in more than one part. In each fold the model trains on the training artificial patients of the other four hospitals. Their remaining artificial patients form the *in-hospital test set* (validation and test parts merged, because nothing is selected on them), and every artificial patient of the held-out hospital forms the *held-out test set* (Figure 1).

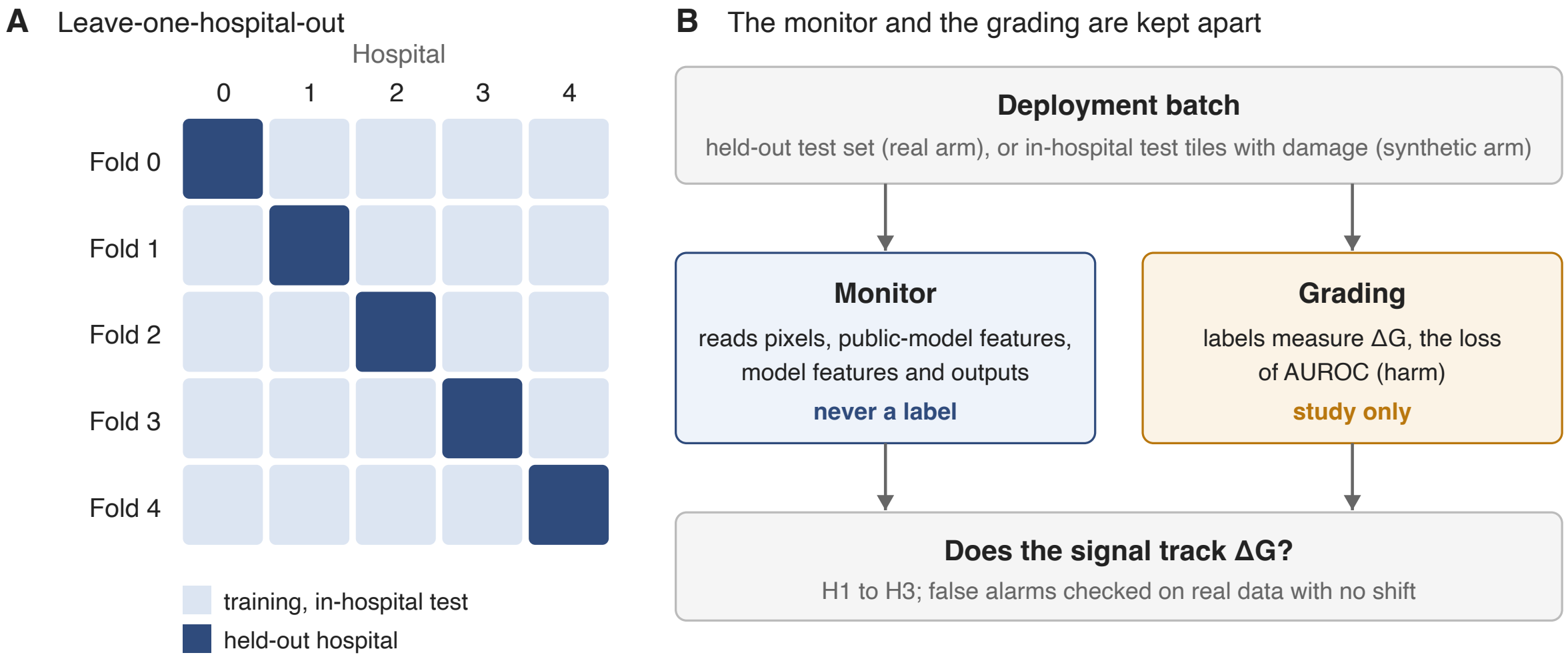

**Figure 1. Study design.** (A) Leave-one-hospital-out folds. (B) The monitor and the grading are kept apart: the monitor reads images and model outputs, and labels are used only to measure harm.

### 4.4 The deployed classifier

The deployed model is a ResNet-50, a standard image network pre-trained on everyday photographs (ImageNet), with a final tumour-versus-normal layer. It was trained on the published WILDS Camelyon17 recipe [46] (WILDS itself trains a DenseNet-121 from scratch): stochastic gradient descent, learning rate 1e-3, momentum 0.9, weight decay 1e-2, batch 32, 10 epochs (as in WILDS v2.0; its 2021 release used 5), no early stopping, flips and 90° rotations only. Four conditions differ only in how stain variation is handled: E1, none (baseline); E2, Macenko normalisation [47]; E3, Reinhard normalisation [48]; and E5, domain-adversarial training [49], which penalises the model for learning which training hospital a tile came from. The numbering follows the repository; a condition E4 was dropped before the plan was committed. Repeat runs with different random starting points (seeds) are treated as noise: results are averaged over them within a fold and never tested across them. Runs are reproducible bit for bit on the same hardware and software. The code was written with a large language model under the author's direction and checked by a separate AI review session before use (see the declaration on generative AI).

### 4.5 Outcomes

Harm is the drop in tile-level AUROC, written $\Delta G$. AUROC is the probability that the model scores a randomly chosen tumour tile above a randomly chosen normal one. For a real hospital, and for synthetic damage of strength d:

$$\Delta G = AUROC(\textit{in-hospital test set}) - AUROC(\textit{held-out test set})$$

$$\Delta G(d) = AUROC(\textit{in-hospital test set}) - AUROC(\textit{same tiles with damage } d)$$

The secondary outcome is the same drop in calibration slope (whether the model's confidence matches its accuracy). Expected calibration error is not used: tiles were sampled one tumour to one normal, so absolute calibration would reflect that sampling. Uncertainty comes from the bootstrap: the analysis is repeated on 2,000 resampled versions of the data, drawing whole artificial patients (within tumour and normal), and the middle 95% of results gives the interval. Conditions that share artificial patients are resampled together. With 4 to 7 tumour clusters per hospital, these percentile intervals understate the true uncertainty and are read as approximate.

### 4.6 Monitor signals

Every monitor compares a new batch of tiles (the *deployment batch*) with a *reference* batch and measures how different they are (Table 2). As pre-registered, the reference is the fold's training tiles, and the deployment batch is the held-out test set, or the in-hospital test set with damage applied. These settings were fixed before any test result (deviation D2): measurements are scaled using the reference; the many image features of Tiers 1b and 2 are compressed to their 50 main directions of variation in the reference (principal components), few enough for Tier 2's covariance to be estimated from the reference tiles; at most 8 tiles per slide are used; and resampling treats each slide as a unit. $MMD^2$ uses a Gaussian kernel whose width is the median distance between reference tiles (from up to 500 drawn at random), set once for each test and kept fixed while the batches are shuffled. Tier 2's covariance is the reference's sample covariance on the 50 components, with a small ridge (0.1% of the average variance) added to its diagonal. Each tier's first statistic in Table 2 is its primary signal for hypotheses H1 to H3. "Tier 1" means Tiers 1a and 1b together.

**Table 2. The access ladder.** Each tier needs less from the vendor than the one below it. Tier 1 is kept even when a vendor cooperates fully, so that a vendor does not control whether its model can be audited.

| Tier | Reads | Needs from the vendor | Primary signal | Secondary |
| --- | --- | --- | --- | --- |
| 1a | 23 pixel statistics per tile | Nothing | $MMD^2$ [27] | Mean Wasserstein distance |
| 1b | Features from a public, frozen image network (ImageNet DenseNet-121; 1,024 per tile); ResNet-50 as a sensitivity check, because it shares the classifier's starting weights | Nothing from the deployed model | $MMD^2$ | Mean Wasserstein distance |
| 2 | The deployed model's internal features (2,048 per tile) and output scores (logits) | Features and outputs | Mean Mahalanobis distance [28] | Mean energy [29] |

*In plain terms:* $MMD^2$ and the Wasserstein distance measure how far apart two sets of measurements are; the Mahalanobis distance measures how unusual each new tile looks against the spread of the reference; the energy score summarises the model's output scores and is higher for unfamiliar inputs. Tier 1 is computed on tiles as they arrive, before any stain normalisation, so it is the same for every condition.

**How alarms are set.** A Tier 1 monitor alarms by a permutation test. The batch labels of whole slides are shuffled (200 times in the main analysis, 99 times in the null checks of Section 5.4) to see how large a difference arises by chance, and the tier alarms when either statistic's p-value is below $\alpha/2$, with $\alpha = 0.05$. A Tier 2 monitor alarms when the batch's mean Mahalanobis distance or mean energy exceeds a threshold set on the reference itself. The threshold is the reference mean plus the upper $\alpha/2$ point of the difference between a bootstrapped batch mean (whole slides drawn) and the reference mean, with the reference's own distances computed out of sample by two-fold cross-fitting. Only the upper tail is tested. The primary rule alarms only when Tier 1b and Tier 2 both alarm (D4), and a condition alarms if at least two of its three repeat runs alarm (D6). Several of these choices proved faulty (Section 5.4).

*What the rule costs, in plain terms:* testing each of a tier's two statistics at $\alpha/2$ keeps the tier's false-alarm rate at or below $\alpha$, at some cost in power. With 99 shuffles the budget is at most 4%, because a p-value then falls below 0.025 in 2% of no-change comparisons. Requiring two tiers to agree can only lower false alarms and power. A majority of three repeat runs would alarm with probability $3p^2 - 2p^3$ (0.007 at $p = 0.05$) if the runs were independent; they share every tile, so the majority's rate lies closer to $p$, and never above $1.5p$ (0.075).

### 4.7 Synthetic-shift arm

Five kinds of damage (*families*) are applied to the in-hospital test tiles as they are scored: out-of-focus blur, striping, clipped tissue, JPEG compression, and stain intensity and colour. No family is assumed harmless. Strengths (*doses*) are matched across families on the average per-pixel colour difference from the original tile (CIELAB $\Delta E$, a standard measure of colour difference). Structural similarity was the first choice of currency but could not serve, because stain damage barely moves it (mean SSIM at least 0.94 at the strongest stain dose on real tiles, against 0.22 for blur). Doses lie on a common grid of $\Delta E$ 2, 4, 6, 8 and 10, with extended doses where a first pilot showed no effect, 36 in all, and were fixed on training-split tiles only. Every tile in a damaged batch receives the same damage, which is a best case for detection; real artefacts usually affect some tiles or slides. Mean colour difference is a common currency, not a measure of equal perceptual or structural size, and every conclusion here about the size of a change is conditional on it.

A dose-range pilot, run before the plan was committed and on training-split artificial patients only, bounded the range (Figure 2) and shows why matching matters. Within a family, a stronger dose almost always means more harm (rank correlation, Spearman 0.96 to 1.0), so any signal that rises with the dose correlates with harm, whatever it measures. Across families at the same colour difference, harm differs widely: at $\Delta E$ 10 the AUROC drop was 0.285 for blur, 0.136 for JPEG, 0.041 for stain, 0.036 for striping and 0.035 for clipped tissue.

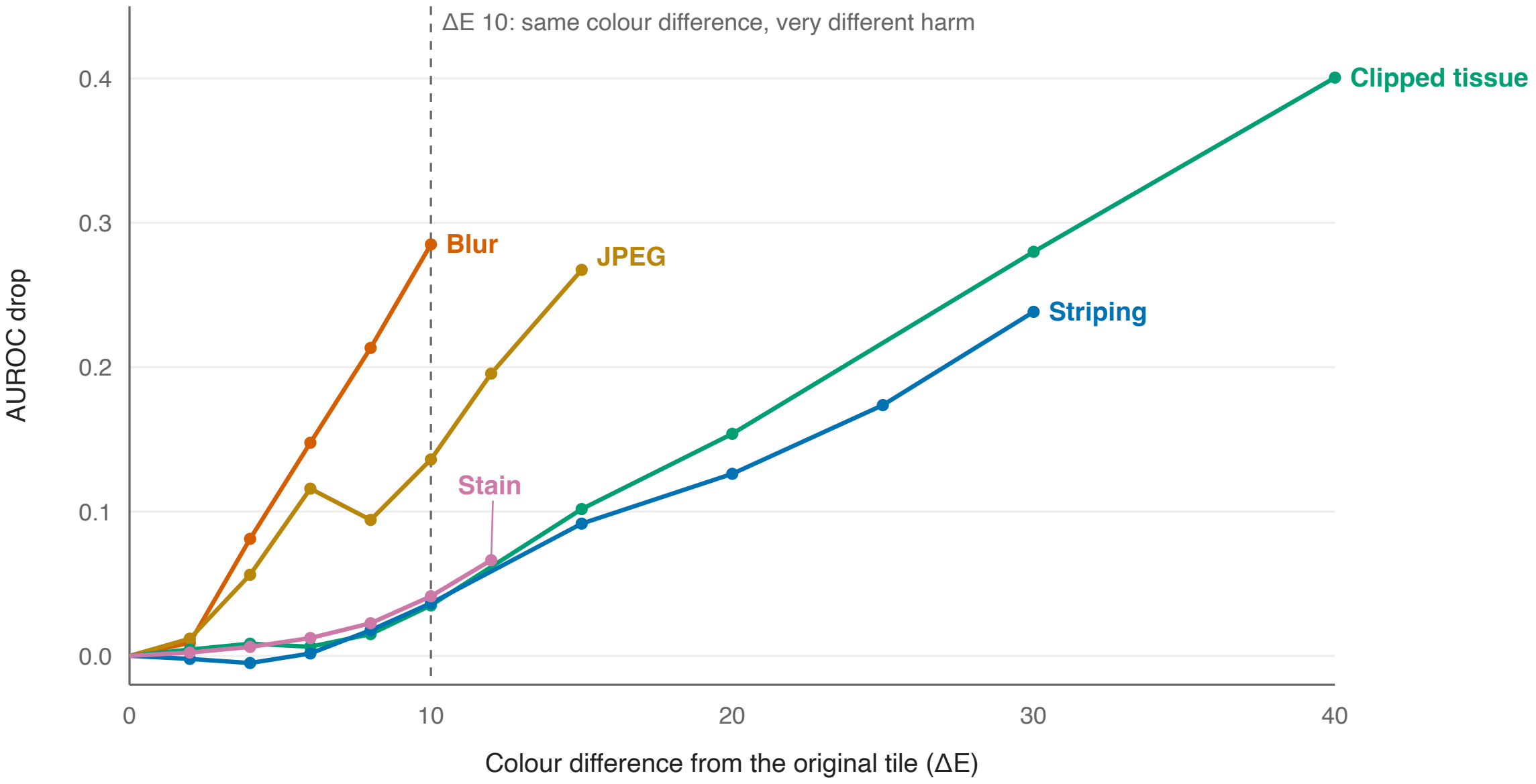

**Figure 2. Dose-range pilot, training-split artificial patients only.** AUROC drop against colour difference ($\Delta E$) for each family, E1 models trained by 5-fold cross-fitting inside the training split (58 artificial patients, 12 with tumour). Families stop at different colour differences. The pilot bounded the dose range; it does not estimate the effects the plan tests. Data and intervals are in the repository.

### 4.8 Hypotheses

**H1, detect.** Within each fold, across the 36 damage conditions, the stronger a monitor's signal, the larger the accuracy loss: a positive rank correlation with $\Delta G$ (Spearman $\rho > 0$, one-sided) for Tier 2 and Tier 1b.

**H2, size of change is not harm.** Across the 36 conditions, accuracy loss is ranked by each monitor signal and by two simple measures of how much the image changed: colour difference ($\Delta E$) and loss of structural similarity (1 − SSIM, where SSIM is the structural similarity index, computed single-scale with scikit-image's default settings over the three colour channels). The quantity of interest is the difference between these rank correlations. $\Delta E$ and SSIM need the original undamaged tile, which a deployed monitor never has, so the comparison favours them: a monitor that merely matches them without the original is already informative.

**H3, a falsifiable prediction written after the pilot.** The pixel-statistics monitor (Tier 1a) will rise steadily with stain strength while stain causes little accuracy loss, so across families it will over-react to stain, and its overall rank correlation with accuracy loss will be lower than Tier 1b's and Tier 2's.

Each hypothesis has stated conditions that would count against it. A secondary comparison, fixed before any test result (deviation D1), asks at each matched dose how many of the 10 pairs of families each measure orders as harm orders them.

**How the correlations are read.** The intervals for $\rho$ resample $\Delta G$ by artificial patient with each monitor's signal held fixed, so they leave out the sampling variability of the signal itself, and resampling pulls $\rho$ slightly down; they are approximate. The 20 fold-by-condition cells per tier are not independent replications: Tier 1 signals are identical across the four conditions, and folds share most of their in-hospital test artificial patients.

**What the design can detect.** If the 36 damage conditions were independent observations, a one-sided test at $\alpha = 0.05$ would detect a Spearman $\rho$ of about 0.42 with 80% power. They are not (doses are nested within families, and every condition reuses the same tiles), so this figure is a guide only. The false-alarm checks use 200 random splits per fold. At a 5% rate one standard error is 1.5 points, and a fold's rate of 16 in 200 (0.08) or more is significant at one-sided 5%, which gives about 86% power to detect a true rate of 0.10.

### 4.9 Analysis

Every per-fold estimate is shown with its own interval. With only five hospitals, results are not averaged into a mean ± SD, and no mixed models or cluster-robust errors are fitted. Rising with strength within one family is a minimum check only. The pooled comparison across families (H2) is primary, with the comparison at equal colour difference as the guard against differences between families (D1). The real-hospital results are descriptive, and each fold's is labelled from its interval: *harm detected* when the lower bound exceeds 0; *clean* when the point estimate is at most 0.01 and the upper bound at most 0.03; otherwise *inconclusive* (deviation D5). The label describes what the data can show, not a property of the change. A realised false-alarm rate is reported for every tier, and a tier whose rate exceeds $\alpha$ by more than simulation error has its alarms left uninterpreted. If in-hospital AUROC reaches 0.98 in the first fold scored, the real-hospital results are treated as uninformative about harm for every hypothesis, because a near-perfect model leaves no room to show a drop.

### 4.10 The confirmatory study

CAMELYON17 served as the rehearsal for a confirmatory study on TCGA, which has real patient identifiers. No value, threshold or tuned setting carries over. The corrected procedure does, and the study's selected results enter it as hypotheses, to be tested on data that did not select them. TCGA's tumour-against-normal task is confounded with preparation, because every normal-tissue slide is a frozen section. The confirmatory study therefore predicts oestrogen-receptor status by immunohistochemistry from breast-cancer diagnostic slides (TCGA-BRCA). It holds out whole submitting sites [1] and watches two deployed models: the ImageNet ResNet-50 used here, and a pathology foundation model (Virchow) [50]. In both, a slide-level prediction weights each tile by its learned importance (gated attention multiple-instance learning [51]).

Harm is graded at two decision thresholds set by rules fixed before scoring. One is a probability of 0.5 after the model's scores are calibrated (Platt scaling) on patients set aside for it; the other is the threshold at which each model's sensitivity and specificity are equal on its own hospitals. Alongside the batch tests, two monitors watch simulated streams of four patients a day: an online conformal martingale and a bootstrap cumulative-sum (CUSUM) chart. Both are judged by the probability of any false alarm within a fixed horizon.

The plan was locked on 6 November 2026 (private development repository, branch `tcga`, commit `e5ea567`), after a pilot on training patients only and before any evaluation patient was scored. Its SHA-256 digest is recorded on the public repository (`docs/tcga_seal.md`), and it is registered on the Open Science Framework (osf.io/mz3ph) under embargo until its results are reported. The confirmatory analyses began after the lock, and the first, for oestrogen receptor, has produced results. They are reserved for their own report, and none is used in this paper. Changes to that plan after the lock are numbered and dated on the same branch and sealed on the public repository; those made after the first results are marked as such there. This manuscript was revised after those first results existed, and the revisions drew only on the CAMELYON17 record, the locked plan and reviewers' comments. The registration can be shared with editors on request.

## 5. Results

### 5.1 Status

All 60 training runs, the pre-registered analysis and the post-hoc analyses were completed between 2 and 4 November 2026. Per-fold results are in the public run log and post-hoc record [43]. Each post-hoc analysis is reported beside the pre-registered result, never in place of it. Sections 5.2 and 5.3 report the study as pre-registered. Section 5.4 sets the pre-registered false-alarm check beside the post-hoc checks it prompted, and Sections 5.5 to 5.7 report exploratory and post-hoc analyses and the changes they led to. A second, slide-level CAMELYON17 round has since been run under its own plan, whose SHA-256 digest is recorded on the public repository (`docs/v0.2_seal.md`); it will be reported separately. The near-perfect-model rule (Section 4.9) did not trigger, narrowly: in the first fold scored, in-hospital AUROC averaged over repeat runs was 0.974 against the 0.98 limit. It was higher in later folds (0.985 and 0.996 in folds 1 and 2), so the real arm had little room to show harm and is read descriptively.

### 5.2 The pre-registered hypotheses

Table 3 gives each hypothesis's outcome as pre-registered, with the faults described in Section 5.4 still in the monitors. Tier 1b came within 0.10 of $1 - \text{SSIM}$ without seeing the original tile, which the plan anticipated as informative, but did not beat it. The plan also specified H2 on the 25 conditions of the common $\Delta E$ grid; that subset is not shown here.

**Table 3. Pre-registered hypotheses, synthetic arm.** Each tier has 20 cells (5 folds × 4 conditions), which are not independent (Section 4.8); $\rho$ is the Spearman correlation between the monitor's signal and $\Delta G$ over the 36 damage conditions.

| Hypothesis | Result | Outcome |
| --- | --- | --- |
| H1, detect: one-sided 95% lower bound of $\rho$ above 0 | Tier 1b (DenseNet-121): 20 of 20 cells, $\rho$ 0.53 to 0.92. Tier 2: 19 of 20 cells, $\rho$ 0.12 to 0.71 | Supported |
| H2, size of change is not harm: monitor's $\rho$ above that of $\Delta E$ or 1 − SSIM | Tier 2 ranked harm worse than $\Delta E$ in 17 of 20 cells (better in none) and worse than 1 − SSIM in all 20. Tier 1b beat $\Delta E$ in 6 of 10 cells for the two normalised conditions (worse in none) and lost to it in 6 of 10 for the other two (better in none); against 1 − SSIM its difference was −0.10 to +0.01, below zero in 14 of 20 cells | Not supported |
| Equal colour difference (secondary, D1): pairs of families, of 10, ordered as harm orders them | 1 − SSIM 5.8 to 8.0; Tier 1a 6.1 to 7.5; Tier 1b 5.5 to 7.7; Tier 2 5.2 to 5.8. Chance is 5, and $\Delta E$, tied by construction, gave 4.8 to 5.4, a guide to the noise. Averaged over folds and doses; range over the four conditions; no intervals | Tier 1a above the noise; Tier 1b not clearly; Tier 2 at chance |
| H3, pixel statistics over-react to stain | Tier 1a ranked harm better, not worse, than Tier 2 in all 20 cells, and better than Tier 1b in every fold for two conditions. The per-tile stain damage barely changed a batch (Section 5.7, item 4) | Failed |

The calibration slope, the secondary outcome, was too noisy to inform: its real-arm intervals were 0.5 to 2.8 wide, and some synthetic cells had no defined slope (D7). On the real hospitals (descriptive), only hospital 2 showed a measurable loss of AUROC, in all four conditions ($\Delta G$ 0.024 to 0.048). For the three conditions other than domain-adversarial training, most of it came from one artificial patient, and with two artificial patients removed it was no longer detectable. Under domain-adversarial training it survived (Section 5.7, item 6).

### 5.3 Deviations

The plan was not edited. Seven deviations were recorded (Table 4), each dated, with its reason.

**Table 4. Deviations from the plan.**

| | Change | When fixed |
| --- | --- | --- |
| D1 | Comparison at equal colour difference becomes the guard against differences between kinds of damage | Before any test result |
| D2 | Each tier's primary signal; feature compression; tiles per slide; the resampling unit | Before any test result |
| D3 | Real-hospital alarms reported beside accuracy loss; Tier 2's no-change check uses one model per fold | Before any monitor result; after fold 0's real-hospital $\Delta G$ for E1 |
| D4 | Which Tier 1 monitor enters the combined alarm rule | Before any monitor result; after fold 0's real-hospital $\Delta G$ for E1 |
| D5 | Three labels for each fold's real-hospital result | After fold 0's real-hospital $\Delta G$, before folds 1 to 4 were scored |
| D6 | A majority of repeat runs decides a condition's alarm | Before any monitor result; after fold 0's real-hospital $\Delta G$ for E1 |
| D7 | Calibration slope is recorded as undefined, not as a number, when the model separates the classes perfectly | Before any calibration-slope result; after the real-hospital AUROC results |

### 5.4 The false-alarm check

A monitor with a 5% false-alarm budget should alarm in at most about 5% of comparisons where nothing has changed. The pre-registered check split each fold's training slides into halves, so both halves held slides of the same artificial patients. By the plan's rule, pixel statistics (0.010 to 0.035) and Tier 2 (at most 0.010) passed. DenseNet-121 passed in fold 0 (0.05) and failed in folds 1 to 4 (0.08 to 0.115), so its alarms there were not interpreted. Deployment, however, brings new patients. Splitting the training artificial patients into halves, 200 times per fold with no change, gave far higher rates for Tier 1 (Table 5, Figure 3). Tier 2 stayed at 0 to 1%, so the pre-registered primary rule, which needs Tier 1b and Tier 2 to agree, was not inflated on this check. Its halves, though, were training tiles that the model has nearly memorised, a fault this check cannot expose (Section 5.7, item 3).

**Table 5. False-alarm rate with no change, range over five folds.** Nominal budget 0.05; with 99 shuffles per test, at most 0.04 is attainable.

| Tier | Halves by slide; shuffle slides (pre-registered check) | Halves by artificial patient; shuffle slides | Shuffle artificial patients; compression fitted on the reference | Shuffle artificial patients; compression fitted on both batches |
| --- | --- | --- | --- | --- |
| 1a pixel statistics | 0.010 to 0.035 | 0.285 to 0.375 | 0.015 to 0.035 | 0.010 to 0.035 |
| 1b DenseNet-121 | 0.05 to 0.115 | 0.40 to 0.55 | 0.035 to 0.080 | 0.010 to 0.055 |
| 1b ResNet-50 | not reported | 0.94 to 0.99 | 0.42 to 0.595 | 0.015 to 0.060 |
| 2 Mahalanobis | at most 0.010 | 0.000 to 0.010 | 0.000 to 0.010 | not applicable |

Each rate is a count out of 200 splits; at a 5% rate one standard error is 1.5 points. Over folds, the mean rate in the last column was 0.023 for pixel statistics, 0.032 for DenseNet-121 and 0.042 for ResNet-50. For a single fold, the 95% Wilson interval is 0.035 to 0.102 at the highest corrected rate (12 of 200) and 0.227 to 0.351 at the lowest uncorrected Tier 1 rate (57 of 200). These intervals describe the random splitting of fixed data, not the sampling of new hospitals. The both-batches arm was run for the Tier 1 rows only. With single slides shuffled and the compression fitted on both batches, Tier 1 rates were 0.21 to 0.43 (post-hoc record, P1b).

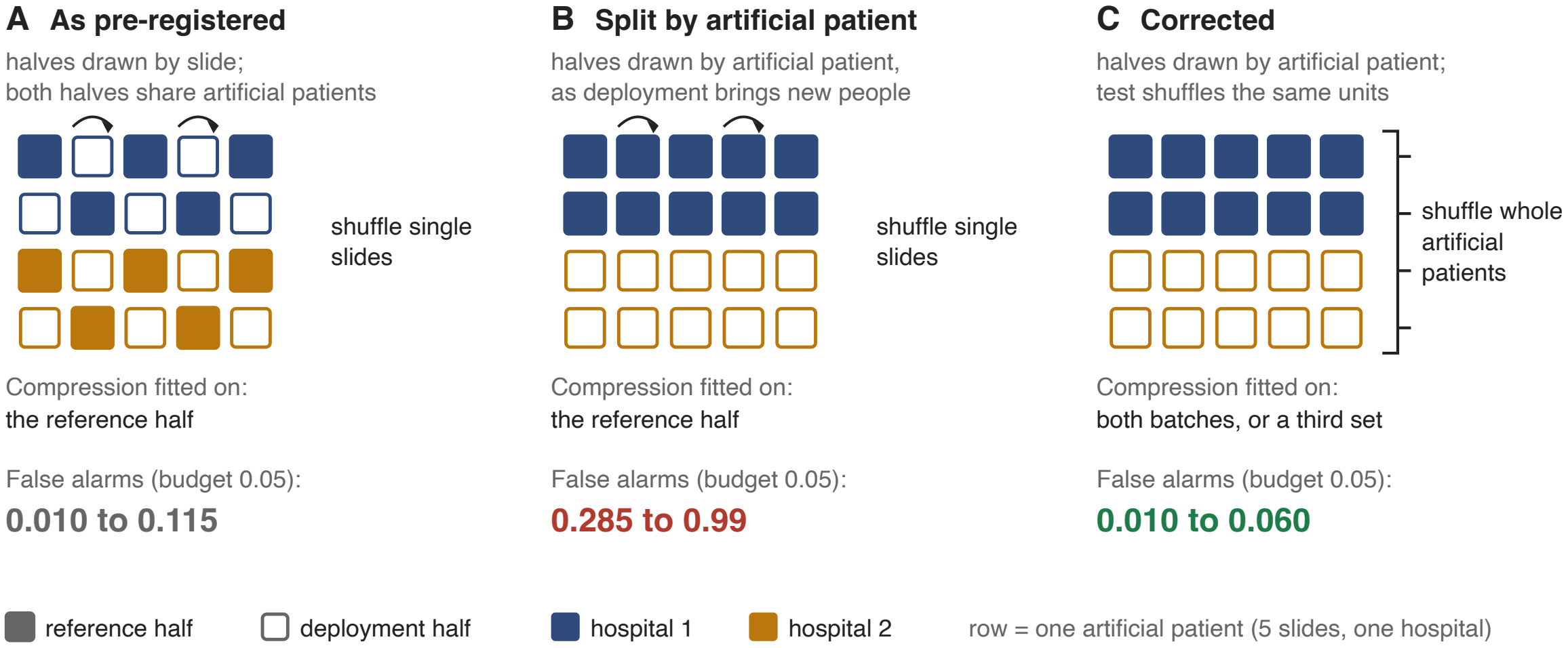

**Figure 3. Schematic of the false-alarm check.** Squares are slides, coloured by hospital; each row is one artificial patient. (A) The pre-registered check: halves drawn by slide, so both halves hold slides of the same artificial patients, and the test shuffles single slides. (B) Halves drawn by artificial patient, as deployment brings new people; the test still shuffles single slides, and the compression is fitted on the reference half. The split shown is an extreme one, for illustration. (C) Corrected: the test shuffles whole artificial patients, and the scaling and compression are fitted on both batches together or on a third set. Rates are ranges over Tier 1 monitors and folds (Table 5).

The two faults are independent. The first breaks the standard requirement that a permutation test shuffle exchangeable units, within any blocks the design imposes [52]. The second breaks the requirement that the whole statistic, including anything fitted to the data, be recomputed under every shuffle. Both are shown here with their size on clinical data.

1. *Shuffle the units the batches were built from, within any groups they were balanced on.* Here the batches differ by artificial patient, and each artificial patient comes from one hospital, so splitting by artificial patient moves hospitals in blocks. The halves' hospital mix then varies far more than shuffling single slides assumes, and the test mistakes that variation for a change. A follow-up on training tiles confirmed this (Table 6); it was specified before it ran, after a dry run of four splits on one fold that is disclosed in the record. Random groups of five slides within a hospital reproduced the fault and random groups across hospitals did not. Normal tiles alone reproduced it, so tumour content is not the cause, and halving within each hospital removed it. Shuffling whole groups held the budget in every arm. In a single laboratory the blocks would be staining runs, days or scanners, and the same rule applies.
2. *Nothing used inside the test may depend on which batch is which.* A compression fitted on one batch does: with many features, it captures that batch's own cases, so the two batches look different even when nothing has changed. With single slides shuffled, the rate stays at 0.21 to 0.43 even with the compression fitted on both batches, so the feature-based tiers need both fixes. The MMD kernel's width was still set on the reference half in every arm (Section 4.6). The corrected rates in Table 5 include that dependence; fitting the width on both batches as well would complete the rule.

**Table 6. Why shuffling single slides fails.** Mean false-alarm rate over five folds, 100 splits per fold, compression fitted on both batches.

| How the halves were formed | Pixel statistics, slides shuffled | DenseNet-121, slides shuffled | Whole groups shuffled (both tiers) |
| --- | --- | --- | --- |
| Random groups of five slides within a hospital | 0.37 | 0.39 | 0.014 to 0.018 |
| Random groups of five slides across hospitals | 0.03 | 0.05 | 0.024 to 0.044 |
| Artificial patients, normal tiles only | 0.36 | 0.38 | 0.024 to 0.034 |
| Artificial patients, halved within each hospital | 0.01 | 0.02 | 0.000 |

Either of two arrangements satisfies the second rule in a live monitor. Fitting the compression on the reference and the new batch together needs no labels, but must be repeated for every batch. Fitting it once on a third set of in-domain data, held apart from the reference and from every deployment batch, needs no refitting. On the same artificial patients the two held the budget equally (ResNet-50 features: 0.026 pooled and 0.021 on a third set, against 0.446 when fitted on the reference alone). The third-set fit had at least as much power under damage (more for pixel statistics, where only the scaling is fitted), so it is carried forward (post-hoc record, P1d and P3).

### 5.5 Accuracy at the decision threshold (exploratory)

The plan graded harm by tile-level AUROC. The WILDS benchmark reports a much larger accuracy gap for its held-out CAMELYON17 hospital [46]. That prompted an analysis not specified in advance, which computed accuracy at a fixed threshold of 0.5 from the existing predictions of the baseline ResNet-50 (E1, averaged over repeat runs). At hospital 2, accuracy fell from 0.945 to 0.760 (18.5 points), with an AUROC loss of 0.043. At hospital 4, it fell from 0.935 to 0.724 (21 points) while AUROC changed by 0.008, a result labelled inconclusive; with Reinhard normalisation (E3) the fall there was 29 points. The loss was in sensitivity alone (specificity stayed at 0.96 to 1.00). At hospital 4 it came from two of the hospital's four outlined slides, each the only slide of its artificial patient, and without them it vanished (E1: from 21 points to −2; E3: from 29 to 4). On one of those slides, 89% of 500 tiles labelled tumour scored below 0.5, yet in one repeat run 98% of its missed tiles still scored above the median normal tile.

Three cautions apply. The tumour labels come from outlines, and the low-scoring tiles lie inside them: fibrous stroma with scattered atypical cells on one slide, pale tumour cells among lymphocytes on the other. Whether they are tumour awaits pathologist review. The second slide is scored almost as poorly in the fold where its hospital is in training (53% of its 357 tiles below 0.5), so the fall is not clearly an effect of the new site. And about 55 of the 500 tiles on the worse slide still score above 0.5, so a slide-level rule that counts tumour-scored tiles could still flag that slide. No intervals were computed, and the result rests on the four outlined tumour slides at that hospital. It shows that a summary of ranking can stay flat while a threshold fails, as aggregate metrics can hide failures in a few cases [42]. The confirmatory study therefore grades harm at the decision threshold (Section 5.7, item 5).

The pre-registered alarm rule (in practice Tier 2) can be read against these falls. It alarmed in all three repeat runs for the two largest, at hospital 4 under E1 and E3, in one of three for E2's 11-point fall and in none for E5's 7-point fall. It also alarmed at hospital 1, where accuracy did not fall. This Tier 2 used the training-tile reference that alarms on unchanged batches (Section 5.7, item 3).

### 5.6 The corrected monitor (post hoc)

Two post-hoc analyses, each specified before it ran, tested the corrected monitor: a held-out reference, whole artificial patients shuffled, and the compression fitted pooled or on a third set. A one-direction stain damage, raising both stains by the same factor in every tile of a batch, cost no AUROC ($\Delta G$ −0.009 to −0.001 at every dose up to $\Delta E$ 12, in every condition). The pixel-statistics monitor alarmed in none of the tests at $\Delta E$ 2, but in 90% at $\Delta E$ 12. DenseNet-121 alarmed in 2 to 30%. Tier 2 alarmed in about none for three conditions and in 18 to 32% for the baseline, against its 12% false-alarm rate there.

On the synthetic arm, with 10 random halvings of the in-hospital test set per fold (50 per monitor), the corrected Tier 1 monitors alarmed on 0 or 1 of 50 unchanged half-batches (95% upper bound about 10%), on 65 to 95% of damage conditions with detected AUROC loss, and on 15 to 51% of conditions labelled clean. Tier 2 with a held-out reference alarmed on 45 to 60% of harmful conditions and on 2 to 12% of unchanged half-batches (up to 6 of 50). The 12%, for the baseline condition, exceeds the budget, so a held-out reference alone did not bring Tier 2 within it. On the real hospitals, the corrected Tier 1 alarmed at every held-out hospital, most strongly at the two with other scanners. After correction, an alarm can be trusted to mean that the images changed; it does not show that AUROC fell.

### 5.7 Further changes for the full study

Beyond the two rules in Section 5.4, the study changed six further things, numbered on from them.

3. *The reference must be held-out data.* The classifier has nearly memorised its training tiles, so a monitor reading the model's own responses flags "unseen" rather than "changed": with the training tiles as reference, Tier 2 alarmed on the undamaged in-hospital test batch in 19 of 60 runs (6, 8, 5 and 0 of 15 for E1, E2, E3 and E5).
4. *A batch-level stain shift must be tested as well as a per-tile one.* The pre-registered stain damage shifts each tile's colour in a random direction, so changes cancel out across a batch and do not resemble a laboratory drifting one way. The post-hoc batch damage raises both stains by the same factor, so it covers over-staining in one direction only. It does not cover a change in the balance between the two stains, under-staining, fading or a change in dye colour.
5. *Tile-level AUROC is not enough.* It can barely move while accuracy at a fixed threshold falls (Section 5.5), a pattern also reported in mammography and histopathology [24]. Performance at the decision threshold must be reported beside it.
6. *A site-level gap must survive removing influential tumour data.* In this small dataset a hospital's gap could rest largely on one or two artificial patients, each a single outlined slide from one person. For one of them, the misses persisted even in the folds where its hospital was in training. Any statement about a site now requires a re-analysis leaving out each artificial patient in turn, and a site alarm is credited only if the harm survives it. This rule belongs to the second CAMELYON17 round, where it is implemented.
7. *The ceiling on artificial patients came from the annotation.* Tile labels need outlines: 50 training slides have them, 34 once slides with isolated tumour cells only are excluded. The same dataset labels all 500 training slides at slide level, 146 of them with micro- or macrometastases in the released labels (36 more with isolated tumour cells only; the organisers' table gives 142 [2]). The next round moves to the slide, the unit a pathologist signs out.

8. *Case mix must be separated from image change.* In the released stage labels, macrometastases (deposits larger than 2 mm [2]) make up 34 to 84% of positive slides by hospital. Sensitivity falls at a site with more small metastases with no change in its images, so slide-level site results must be read beside stage-standardised ones.

## 6. Discussion

For these monitors and this model, the answer to the title's question is: not yet. Their signals rose with harm, but simple measures of image change ranked harm as well or better, and at equal colour difference the monitors ordered kinds of damage by harm little better than chance. After correction they still alarmed on many changes with no detectable loss of AUROC, and at every held-out hospital, including the three that share one scanner and showed no measurable loss. They detect a change of site. A monitor like this can still trigger a labelled check, but its alarm is not evidence of harm, which has to be shown against labels, at the decision threshold.

The false-alarm result is the most reusable. The pre-registered null check passed for two tiers and failed mildly for the third, because it shared the monitor's assumption. Split by artificial patient, as new patients would arrive in deployment, the image-based monitors alarmed in a third to a half of the comparisons where nothing had changed (nearly all, for one variant), while the third monitor stayed at or below 1%. Anyone building drift monitors for clustered clinical data should expect the same risk. Box 1 lists the checks this study produced.

**Box 1. Checking a drift monitor's false alarms**

- Test false alarms on real data with no change, split the way deployment splits it: by patient, slide group or site, or in one laboratory by staining run, day or scanner. Single slides or tiles are not enough.
- Shuffle the units the batches were built from, within any groups they were balanced on.
- Keep everything inside the test statistic blind to which batch is which: fit any scaling, compression or kernel width on both batches together, or once on a third set.
- Use held-out data as the reference for any monitor that reads the deployed model.
- Grade alarms against accuracy at the decision threshold as well as AUROC.

A laboratory weighing such a monitor now can take three practices from these results. Treat an alarm as a prompt for a small labelled check. Before relying on a monitor, measure its false alarms on the laboratory's own recent cases with no known change, split by staining run, day or scanner. And keep a held-out set of recent local cases as the reference for any monitor that reads the model, as in Box 1. How large a batch and a reference must be, which alarm should trigger which action, and what each tier costs to run were not measured here and have to be set locally.

In a laboratory, such a monitor would supply the trigger between verifications and leave verification itself in place. CLIA already expects this of instruments: calibration verification is due "at least once every 6 months" and whenever, among other triggers, "control materials reflect an unusual trend or shift, or are outside of the laboratory's acceptable limits, and other means of assessing and correcting unacceptable control values fail to identify and correct the problem" [53]. Whether that provision applies to AI is not settled, so the comparison is an analogy only. The value would be practical: labelled checks are costly, so they are best run when something has moved [11]. A cheap trigger matters most where pathologist time and reference tests are scarcest. The threshold analysis (Section 5.5) shows why such a trigger has to be judged at the operating point: an AUROC-based grade called one hospital's change inconclusive while accuracy at the threshold fell by 21 points, a fall carried by two slides.

The study covers detection only. Two stages follow: describing where drift lies and what kind it is, and prescribing a response, such as re-scanning, re-exporting or resetting the operating threshold, as prediction alignment does [24]. Each should be graded with labels in the study and need none in the laboratory. Several extensions are untested. More powerful detectors of change [30,32,33] may gain power against change without gaining it against harm. Signal weights could be learned on labelled reference data, as in MMC+ [12], kept apart from the damage used for grading. Reliability scores from the model's outputs, such as SUDO [25], could be added. And a rung between Tier 1b and Tier 2 could read only output scores, as black-box shift detection does [19,20], since vendors expose scores more readily than internal features. Tier 2's energy score needs only the outputs, but here it served beside the Mahalanobis distance in Tier 2's alarm and was not graded on its own.

**Limitations.**

- *Data*. CAMELYON17's patients are artificial, and real patients may span a split within a hospital, which would flatter in-domain results; TCGA, with real identifiers, is needed to settle this. Tumour data come from 4 to 7 artificial patients per hospital, so the real arm is descriptive, and five hospitals give little basis for generalising across sites. Tumour labels are outlines whose fidelity has not been reviewed by a pathologist.
- *Scale and model*. The study is small by computer-vision standards (11,763 tiles from 32 tumour slides) and works at tile level on curated 1:1 tiles. It uses an ImageNet ResNet-50; the confirmatory study adds a pathology foundation model. WILDS, which trains differently and holds out what appears to be hospital 2, reports a fall of about 23 points of accuracy there [46], against 18.5 points at a 0.5 threshold here.
- *Damage*. Synthetic damage is not real drift. It reaches every tile of a batch, the stain damage covers random per-tile shifts and one-direction over-staining only, and its common currency is mean colour difference; no learned perceptual distance such as LPIPS [54] was used. CAMELYON17 is not a temporal stream, so this study cannot show a monitor catching drift as it happens; MMC+ is ahead here, with a two-year consecutive stream [12].
- *Monitors and power*. The monitors are standard statistics (single-kernel MMD, mean Mahalanobis distance on 50 components, settings not varied); none was graded on output scores alone, and the stronger detectors in Section 2 were not compared. The design's power is modest (Section 4.8), and batch size was not varied. The method assumes covariate shift (the images change while the meaning of a diagnosis does not).
- *The correction*. The corrected procedure was designed after the failure and checked on the same training tiles; the confirmatory study is its first test on data that did not select it. The false-alarm results say nothing about power.
- *Software*. The study imported the monitor package from its public source repository before its 0.1.2 release, with Tier 2 testing the upper tail only; from 6 November 2026 the package tests the Mahalanobis distance in both tails. Each result records the commit it used [43].
- *Other*. The regulatory analysis describes rules, proposals and public documents as of 11 November 2026, is not legal advice, and may change. This is a single-author study; every step is public so that others can check it.

## 7. Conclusions

A label-free monitor needs two checks before its alarms are trusted. Its false-alarm rate must hold on real data split as new patients and sites arrive, and its alarms must follow harm at the decision threshold. Here the false-alarm check failed when split by artificial patient and passed once two faults were fixed. No monitor tested separated changes that lowered AUROC from changes that did not, and none was graded at the decision threshold. The confirmatory study on TCGA, with real patient identifiers and harm graded at the decision threshold, will show whether a corrected monitor can meet both.

## Declarations

**Ethics.** This study used only openly available, de-identified data (CAMELYON17; TCGA open-access diagnostic slides). No new data were collected and no patient was contacted. The author's doctoral project is classified as exempt by the Harrisburg University Institutional Review Board.

**Funding.** This work received no funding.

**Competing interests.** The author declares no competing interests, and received no payments or services from any third party in the past 36 months that could be perceived to influence this work. The author developed the monitoring method evaluated here and maintains the open-source `wsidrift` package (MIT licence), and receives no income from it.

**Data availability.** CAMELYON17 is available from the challenge site (camelyon17.grand-challenge.org). TCGA slides are available from the NCI Genomic Data Commons (portal.gdc.cancer.gov). Derived tables and results are in the repository; slides and tiles are not redistributed.

**Code availability.** Pipeline, analysis plan, deviations, post-hoc analyses, research log and run log: github.com/athakur569/stainrob-benchmark. Monitor package: github.com/athakur569/wsidrift and pypi.org/project/wsidrift.

**Declaration of generative AI and AI-assisted technologies.** The author conceived the study, set its questions, and made or approved the design and analysis decisions recorded in the plan, the deviations and the logs. Claude (Anthropic), a large language model, wrote the code, ran the analyses and drafted and revised this manuscript under the author's direction; a separate AI session reviewed the code and checked sources independently, and automated reviewing tools commented on drafts. Checks of numbers against the logs, of quotations against primary sources and of references against publisher and preprint records were made by the AI sessions and by scripts; errors found this way, and how they were caught, are recorded in the public logs. The author reviewed the manuscript and takes full responsibility for its content. AI tools are not authors.

**Author contributions.** A.T. conceived and designed the study, directed the analysis, and wrote the manuscript with the assistance declared above.

## Appendix A. Regulatory context and the public FDA record

**Laboratory rules.** Under CLIA, a laboratory must, "At least twice annually", verify the accuracy of "any test or procedure it performs that is not included in subpart I" [3]. For proficiency testing, pathology means gynaecologic cytology only [4], so histopathology falls under that duty. CMS cited this requirement at 548 laboratories in 2024, the sixth most common standard-level deficiency [55]. Its survey guidance gives examples of how to comply: "blind testing of materials with known values, other external assessment programs, split samples with another laboratory instrument or method, comparison with photomicrograph slides from a reference source" [5]. Each relies on a known answer or a comparator, and the guidance does not mention artificial intelligence, algorithms or whole-slide images [5].

**Whether the duty reaches a deployed model.** The College of American Pathologists told the Department of Health and Human Services in February 2026 that AI models "may undergo performance drift and must be monitored", "at least as frequently as conventional test systems", and that, for non-medical devices, evaluation should account for "the stability of local input data" [6]. In July 2026 CMS and the Centers for Disease Control and Prevention asked laboratories, "What methods do laboratories use to verify the performance of the software functions (including image resolution accuracy and quality, and AI tools as well as the performance of computers and monitors) used with a test system?" and what role such tools play in interpreting histopathology slides [7]. In the same month CMS proposed, and in November 2026 finalised as an interim payment policy for 2027, treating stand-alone algorithmic analyses of laboratory data as "other diagnostic tests" that "may not currently require laboratory services or entities, regulated by CLIA, to perform them" [8]; the codes it designated include image-based pathology algorithms for prostate, breast and lung whole-slide images, and the final rule adds that the policy "does not seek to make changes to the requirements governing CLIA-certified laboratories" [8]. A further proposal, open for comment until December 2026, would update the CLIA rules for digital images without mentioning algorithms [56]. The payment policy is final but interim, and the CLIA questions remain open.

**Devices.** The regulation for pathology AI software tells users to "employ appropriate procedures and safeguards (e.g., quality control measures, etc.) to assure the validity of the interpretation" [9], and names no method. Seven devices sit under the five pathology AI product codes (QPN, QYV, SFH, SHW, SIX), re-queried on openFDA on 4 November 2026 and again on 30 November 2026, with no change: DEN200080 Paige Prostate; DEN210035 Genius Digital Diagnostics; K241232 Galen Second Read; DEN240068 ArteraAI Prostate; K254115 ArteraAI Breast; K253561 Aperio iQC DX; K260023 TumorSight Risk. All 138 pages of their public summaries were read by text extraction and optical character recognition, because 31 pages have no text layer. Across them, *drift*, *revalidation*, *recalibration*, *retraining*, *periodic* and *ongoing* do not occur. Every occurrence of *monitor*, *surveillance*, *post-market*, *real-world* and *degradation* was read in context and concerns display screens, instrument motion control, clinical-trial conduct, active surveillance of prostate cancer, standard adverse-event reporting language, cybersecurity, usability or lamp ageing. One summary states that cytologist workload limits "should be reassessed every six months", which concerns human workload. Two devices carry a Predetermined Change Control Plan, which is manufacturer-side.
Limits: decision summaries are not full labelling, optical character recognition can misread, and a device classified elsewhere would be missed. FDA's list of AI-enabled devices was used as a cross-check.